\documentclass[11pt]{article}
\ifdefined\pdfminorversion\pdfminorversion=7\relax\fi 

\usepackage[preprint]{acl}

\usepackage{times}
\usepackage{latexsym}
\usepackage[T1]{fontenc}
\usepackage[utf8]{inputenc}
\usepackage{microtype}
\usepackage{inconsolata}

\usepackage{graphicx}
\usepackage{amsmath,amssymb}
\usepackage{booktabs}
\usepackage{tikz-cd}
\usepackage{multicol}
\usepackage{algorithm}
\usepackage{algpseudocode}

\title{BayesianRAG: Community-Grounded Belief Propagation for Adaptive Multi-Hop Retrieval-Augmented Generation}

\author{Tingkai Mu, Lesen Zhao and Jun Xu%
\thanks{\protect\hypertarget{Hfootnote.1}{}Corresponding author: Jun Xu (xujunqgy@hit.edu.cn). The authors are with the School of Mechanical Engineering and Automation, Harbin Institute of Technology Shenzhen, Shenzhen, Guangdong, China, 518055.}%
}

\begin{document}
\maketitle

\begin{abstract}
Retrieval-Augmented Generation (RAG) remains challenging for complex multi-hop question answering, where evidence is scattered across multiple passages, entities, and reasoning steps. Existing graph-based or decomposition-based RAG methods often suffer from weakly grounded subquestion decomposition, local confidence-based expansion, and noisy graph retrieval. We propose BayesianRAG, a community-grounded probabilistic framework that models multi-hop RAG as adaptive answerability estimation over a query tree. BayesianRAG uses graph communities to guide decomposition and retrieval, estimates both local answerability and root-level contribution for each query-tree node, propagates answerability beliefs to estimate the root posterior, and applies Expected Posterior Improvement to select globally useful nodes for further retrieval. Experiments on four multi-hop QA benchmarks show that BayesianRAG improves answer quality and evidence recall over strong RAG and reasoning baselines, with ablations confirming the effectiveness of its key components.
\end{abstract}

\begin{figure}[t!]
\vspace{-1.2em}
\centering
\includegraphics[width=\columnwidth]{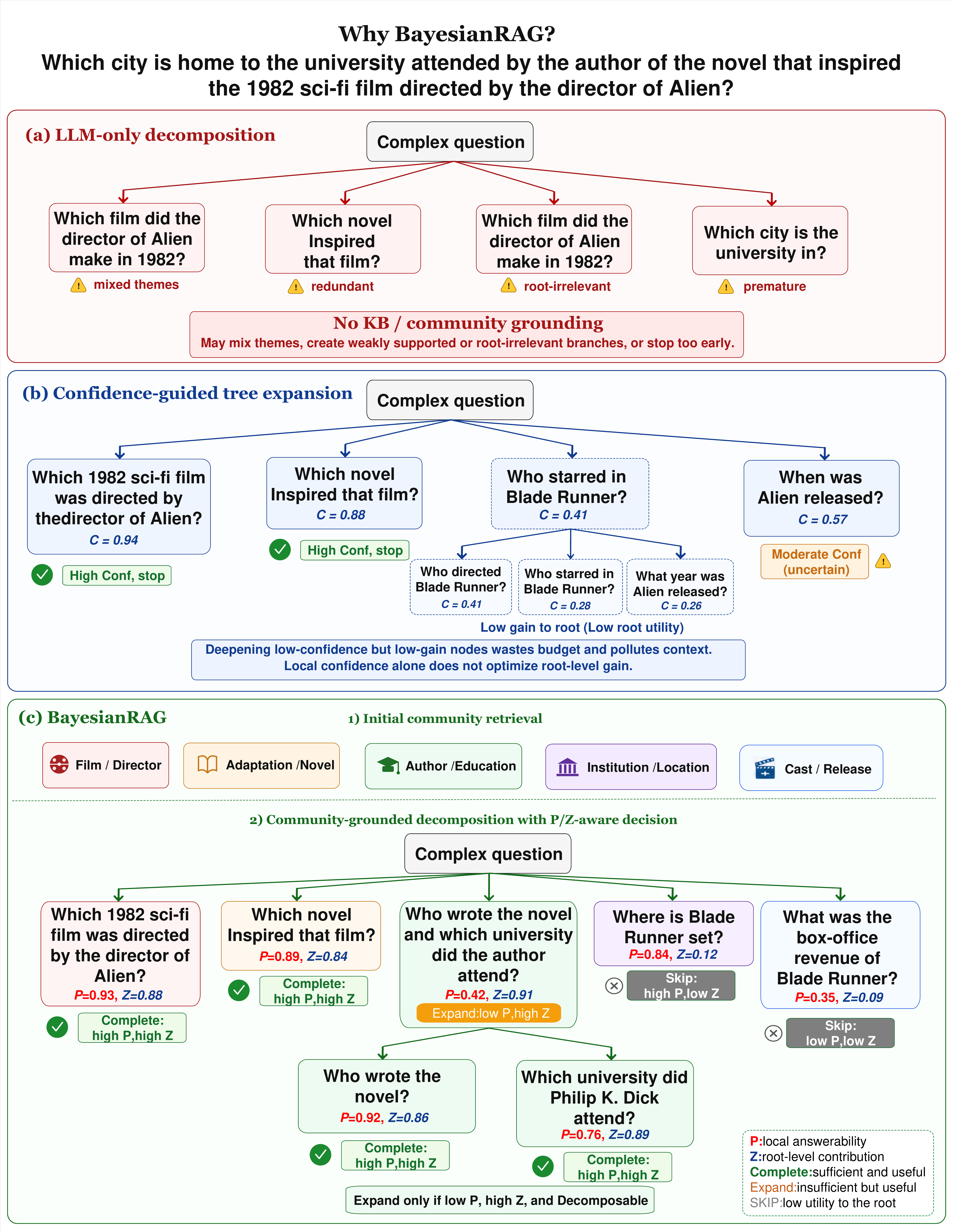}
\caption{
Motivation of BayesianRAG. 
LLM-only decomposition may produce subquestions that are weakly grounded in the corpus, while confidence-guided expansion may spend retrieval budget on low-confidence but root-irrelevant branches. 
BayesianRAG grounds decomposition in graph communities and expands nodes according to both local answerability $P_i$ and root-level contribution $Z_i$, enabling useful but insufficient nodes to be expanded while irrelevant branches are skipped.
}
\label{fig:teaser}
\end{figure}

\section{Introduction}

Retrieval-Augmented Generation (RAG) improves the factuality and reliability of large language models by retrieving external evidence before generation \citep{lewis2020retrieval,guu2020retrieval,borgeaud2022improving}. 
However, complex multi-hop question answering remains challenging for standard retrieve-then-generate pipelines, because supporting evidence is often scattered across multiple passages, entities, and reasoning steps. 
Flat retrieval based mainly on semantic similarity may fail to capture how distributed evidence should be connected and composed \citep{karpukhin2020dense}.

Recent work has explored graph-based retrieval, query decomposition, and structured reasoning for multi-hop RAG \citep{edge2024local,gutierrez2024hipporag,kabir2025logic,jiao2026prunerag}. 
Although these methods improve evidence discovery and reasoning control, three limitations remain. 
First, decomposition is often driven mainly by LLM-inferred textual or logical structures. 
Without grounding subquestions in corpus-level communities, the model may repeatedly ask about overlapping entities or split a coherent knowledge module into redundant subquestions. 
Second, expansion and pruning are commonly guided by local confidence or heuristic rules, but local uncertainty does not necessarily imply usefulness to the original question. 
Third, graph retrieval can connect distributed evidence, but uncontrolled graph expansion may introduce noisy or weakly relevant contexts, especially when automatically constructed graphs contain extraction errors or ambiguous relations \citep{zhuang2025linearrag}.

These challenges suggest that complex multi-hop RAG should be formulated as an adaptive decision process rather than simply retrieving more passages or generating more subquestions. 
An effective system should determine how to decompose a question according to the corpus structure, whether each subquestion is currently answerable, and which additional retrieval action is expected to improve the answerability of the original question. 
Accordingly, BayesianRAG targets complex and high-difficulty multi-hop scenarios where answer reliability and evidence accuracy are more important than extreme end-to-end latency. 
It intentionally trades additional computation in community-aware retrieval, posterior estimation, belief propagation, and adaptive deepening for more reliable evidence selection and generation.

In this paper, we propose \textbf{BayesianRAG}, a community-grounded probabilistic framework for adaptive multi-hop RAG. 
Offline, BayesianRAG constructs a heterogeneous entity-passage graph, detects graph communities, and builds a Community Adjacency Graph (CAG). 
Online, it aligns the question to pre-detected communities, constructs a community-grounded query tree, estimates node answerability posteriors, propagates beliefs to obtain the root posterior, and uses Expected Posterior Improvement to deepen globally useful nodes.

Our main contributions are summarized as follows:
\vspace{-0.55em}
\begin{itemize}
    \setlength{\itemsep}{0pt}
    \setlength{\parsep}{0pt}
    \setlength{\parskip}{0pt}
    \setlength{\topsep}{0pt}
    \setlength{\partopsep}{0pt}
    \item We propose a community-grounded RAG framework that uses offline graph communities to guide online retrieval, non-redundant query decomposition, and evidence organization.
    \item We formulate adaptive multi-hop RAG as answerability estimation over a query tree, where local answerability and root-level contribution are jointly modeled through belief propagation.
    \item We introduce EPI-guided adaptive deepening and validate BayesianRAG on multi-hop QA benchmarks with ablation studies.
\end{itemize}
\vspace{-0.5em}

\section{Related Work}

\subsection{Retrieval-Augmented Generation for Multi-hop QA}

Retrieval-Augmented Generation (RAG) improves the factuality of large language models by incorporating external evidence into generation \citep{lewis2020retrieval,guu2020retrieval,borgeaud2022improving,izacard2021leveraging}. Standard sparse or dense retrieval pipelines are effective for simple factual questions, but complex multi-hop QA often requires evidence distributed across multiple passages, entities, and reasoning steps \citep{karpukhin2020dense,robertson2009probabilistic}. Recent iterative and reasoning-augmented methods, such as ReAct, IR-CoT, Self-RAG, and adaptive retrieval, dynamically invoke retrieval during reasoning \citep{yao2022react,trivedi2023interleaving,asai2024self,jeong2024adaptive}. However, multi-step retrieval may introduce redundant queries, noisy contexts, and evidence forgetting, suggesting that complex RAG requires better control over evidence organization and retrieval decisions.

\subsection{Graph-based RAG}

Graph-based RAG methods organize documents, entities, passages, or concepts into explicit graph structures to support cross-document evidence discovery. Existing approaches use knowledge graphs, hierarchical summaries, community structures, or graph propagation to improve retrieval for multi-hop queries \citep{edge2024local,sarthi2024raptor,guo2024lightrag,gutierrez2024hipporag,sun2024think,gutierrez2025rag,he2024g,luo2026gfm,ni2025stepchain}. These methods show that graph structure is useful for connecting distributed evidence. However, many of them mainly use graphs as retrieval indices, while less attention is paid to using graph communities to guide query decomposition or retrieval-budget allocation. In addition, graph expansion can introduce noisy contexts when the constructed graph contains extraction errors or weakly relevant edges.

\subsection{Structured and Uncertainty-aware Reasoning}

Query decomposition and structured reasoning methods decompose complex questions into subquestions and organize intermediate reasoning steps. LogicRAG constructs a query dependency graph, while PruneRAG builds a query tree and uses confidence-guided pruning to reduce redundant expansion \citep{kabir2025logic,jiao2026prunerag}. Uncertainty-aware RAG methods further use confidence, calibration, or self-reflection to decide whether retrieval is needed or whether an answer should be accepted \citep{guo2017calibration,asai2024self}. Although effective, these methods usually rely on LLM-inferred structures or local confidence signals. BayesianRAG differs by grounding query decomposition in graph communities, separating local answerability from root-level contribution, propagating node beliefs to estimate the root posterior, and using Expected Posterior Improvement to select retrieval actions with global utility rather than local uncertainty alone.

\section{Method}

\begin{figure*}[t]
\centering
\includegraphics[width=\textwidth]{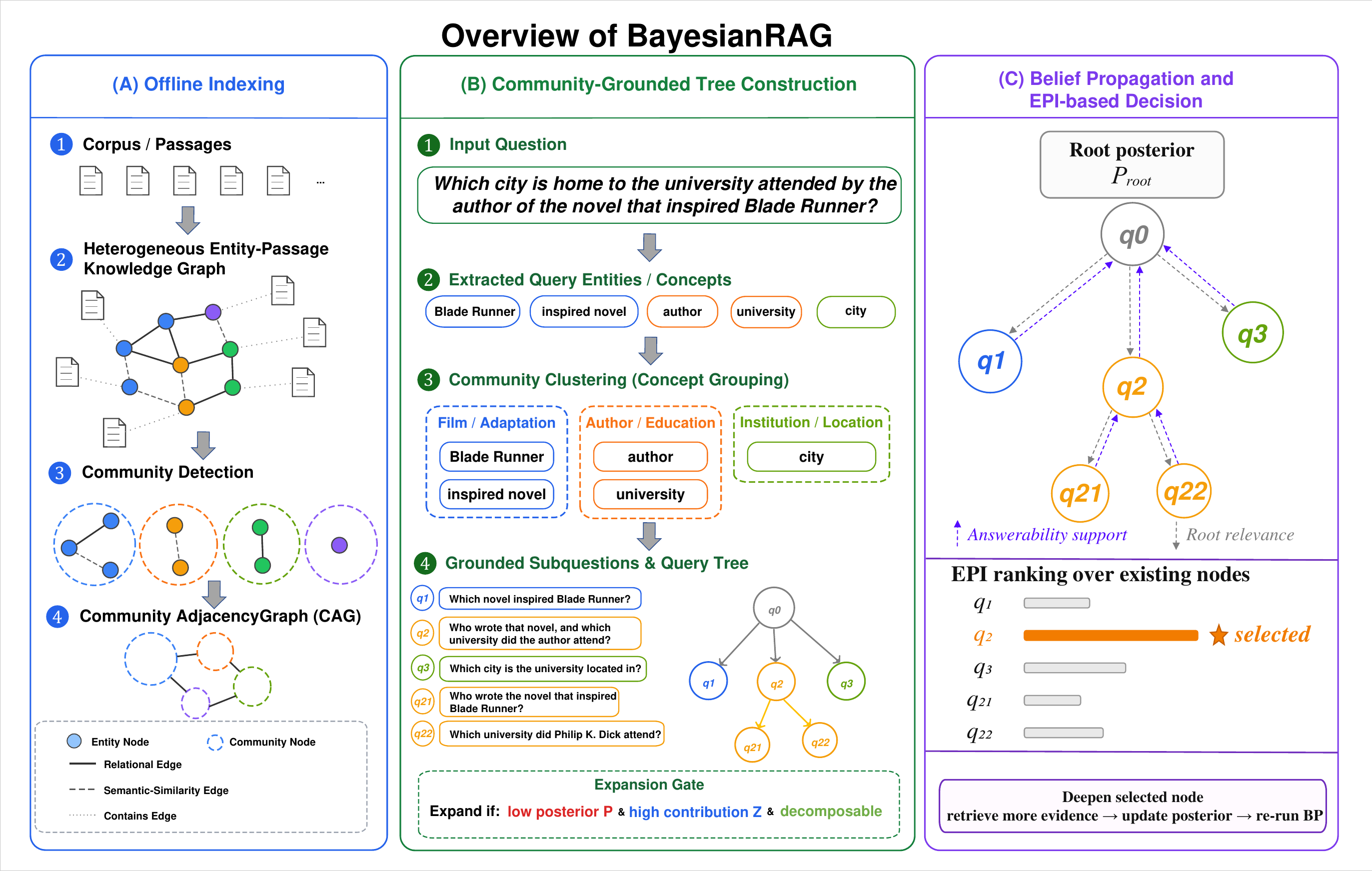}
\caption{
Overview of BayesianRAG. 
The framework contains three phases. 
(A) Offline indexing constructs a heterogeneous entity-passage knowledge graph from passages, detects entity communities, and builds a Community Adjacency Graph (CAG). 
(B) Community-grounded tree construction aligns the input question to query entities, maps these entities to pre-detected graph communities, generates subquestions from community-level entity groups to reduce redundant decomposition, and expands the query tree through an expansion gate based on low posterior, high contribution, and decomposability.
(C) Belief propagation and EPI-based decision operate on the constructed tree: BayesianRAG propagates answerability support and root relevance to estimate the root posterior, ranks existing nodes by Expected Posterior Improvement, and deepens the selected node through incremental retrieval, posterior update, and repeated belief propagation.
}
\label{fig:framework}
\end{figure*}

We propose \textbf{BayesianRAG}, a community-grounded probabilistic framework for adaptive multi-hop retrieval-augmented generation. As shown in Figure~\ref{fig:framework}, BayesianRAG consists of three phases. Phase A performs offline indexing by constructing a heterogeneous entity-passage knowledge graph, detecting graph communities, and building a Community Adjacency Graph (CAG). Phase B performs community-grounded tree construction: the input question is aligned to graph communities, decomposed into grounded subquestions, and expanded into a query tree according to local posterior $P_i$, build-time root contribution $Z_i^{\mathrm{build}}$, and decomposability. Phase C performs belief propagation and EPI-based decision: after the query tree has been constructed, BayesianRAG propagates answerability beliefs to estimate the root posterior, ranks existing nodes by Expected Posterior Improvement, and deepens selected nodes through incremental retrieval without changing the tree topology.

Throughout the paper, we use \textsc{Expand} to denote tree construction actions that create child nodes, and \textsc{Deepen} to denote post-construction evidence refinement on existing nodes. The full inference procedure is provided in Appendix~\ref{app:algorithm}.

\subsection{Overview and Problem Formulation}

Given an input question $q_0$, BayesianRAG models complex multi-hop question answering as an adaptive inference process over a query tree:
\begin{equation}
\mathcal{T}=(\mathcal{V}_T,\mathcal{E}_T),
\end{equation}
where each node $v_i\in\mathcal{V}_T$ represents a subquestion $q_i$, and each edge $(v_p,v_i)\in\mathcal{E}_T$ indicates that $q_i$ is decomposed from its parent question $q_p$. The root node $v_0$ corresponds to the original question $q_0$.

Following probabilistic graphical models \citep{koller2009probabilistic,pearl2014probabilistic}, for each node, we introduce a binary latent variable:
\begin{equation}
X_i\in\{0,1\},\quad P_i=P(X_i=1\mid e_i),
\end{equation}
where $X_i=1$ means that the subquestion is sufficiently answerable under the current evidence for downstream reasoning, and $e_i$ denotes the observed evidence features from retrieval, generation, and graph structure.

This binary state is a decision-oriented abstraction rather than a claim that answer quality is intrinsically binary. In practice, answerability is continuous, but BayesianRAG uses $X_i$ to represent whether the current evidence crosses a sufficient-support threshold. The uncertainty of this decision is still modeled continuously by the posterior $P_i\in[0,1]$, which is used for expansion, belief propagation, and deepening decisions.

The posterior $P_i$ measures local answerability. In addition to local answerability, BayesianRAG assigns each node a contribution score $Z_i$, which measures how useful the subquestion is for answering the root question. $P_i$ measures whether the node itself is answerable under the current evidence, whereas $Z_i$ measures whether the node contributes to the root question. During tree construction, a low-posterior node should not be expanded into child subquestions if it is peripheral to the root question; after the tree is constructed, such nodes may still be considered for deepening only when they have sufficient root-level contribution and positive EPI.

The goal of BayesianRAG is not only to answer individual subquestions, but also to estimate whether the original question is sufficiently supported by all evidence collected in the query tree. We define the root posterior as:
\begin{equation}
P_{\mathrm{root}}=P(X_0=1\mid \mathbf{e}),
\end{equation}
where $\mathbf{e}=\{e_i\}_{v_i\in\mathcal{V}_T}$ denotes the evidence observed across the query tree. BayesianRAG uses $P_{\mathrm{root}}$ as a global stopping and decision signal.

\subsection{Community-Grounded Retrieval and Decomposition}

BayesianRAG uses graph communities to ground both retrieval and decomposition. In the offline stage, we extract entities and relations from the corpus, build a heterogeneous graph with entity and passage nodes, and apply community detection to obtain a set of knowledge communities $\mathcal{C}=\{C_1,\ldots,C_K\}$. This also gives an entity-to-community mapping:
\begin{equation}
\phi: \mathcal{E}\rightarrow \mathcal{C},
\end{equation}
where $\phi(e)$ denotes the community assigned to entity $e$. Since entities within the same community are densely connected in the corpus graph, each community can be viewed as a coherent knowledge module. We further construct a Community Adjacency Graph (CAG), where nodes are communities and edges connect communities that share supporting passages. This graph provides a coarse-grained structure for controlled cross-community retrieval.

During inference, each question node $q_i$ is first aligned to relevant entities through ANN-based entity matching. These entities are then mapped to the pre-detected communities by $\phi$, yielding community-specific entity groups:
\begin{equation}
\mathcal{E}_{i,k}=\{e\in\mathcal{E}(q_i)\mid \phi(e)=C_k\}.
\end{equation}
The primary community $c_i$ and its CAG neighborhood determine the retrieval scope. Instead of performing unrestricted graph traversal over the full graph, BayesianRAG retrieves evidence only from the CAG neighborhood of the aligned communities. It then performs graph propagation within the constrained subgraph and aggregates entity scores into passage scores to obtain node-level evidence $\mathcal{R}_i$.

The same community assignment is used before generating subquestions. When a node has insufficient answerability but remains important to the root question, BayesianRAG does not ask the LLM to freely decompose the question. Instead, it first groups query-relevant entities by their community membership and then prompts the LLM to generate one subquestion for each coherent community-level entity group. For large communities, we optionally further split entities within the same community by semantic similarity. This two-stage procedure, community-level hard grouping followed by optional intra-community semantic splitting, encourages each subquestion to focus on a distinct knowledge module. As a result, sibling subquestions are less likely to repeatedly cover the same entities, which reduces redundant, overly fine-grained, or weakly supported decomposition.

After community-grounded subquestion candidates are produced, BayesianRAG still needs to decide whether a node should actually be expanded. During tree construction, the full query tree is not yet available, so BayesianRAG uses a build-time contribution score:
\begin{equation}
Z_i^{\mathrm{build}}
=
\frac{1}{3}
\left(
G_{\mathrm{cov}}(v_i)
+
S_{\mathrm{topo}}(v_i)
+
S_{\mathrm{novel}}(v_i)
\right).
\end{equation}
Here, $G_{\mathrm{cov}}(v_i)$ measures whether the node introduces entities beyond the root question, $S_{\mathrm{topo}}(v_i)$ measures the CAG-based proximity between the node community and the root community, and $S_{\mathrm{novel}}(v_i)$ penalizes redundancy with previously explored nodes. A node is expanded only when it is insufficiently answered, useful to the root question, and decomposable:
\begin{equation}
\begin{aligned}
\mathrm{Expand}(v_i)=
\mathbb{I}\big[
&d_i<D_{\max}
\wedge
P_i<\theta_{\mathrm{post}}\\
&\wedge Z_i^{\mathrm{build}}\ge\theta_Z\\
&\wedge \mathrm{Decomposable}(q_i)
\big].
\end{aligned}
\label{eq:expand-gate}
\end{equation}
Eq.~\eqref{eq:expand-gate} presents the main expansion criterion. In implementation, we use a soft gate that also preserves the root node and cross-community nodes when $Z_i^{\mathrm{build}}$ is unstable at the early construction stage. Details are provided in Appendix~\ref{app:contribution}.

\subsection{Bayesian Answerability Estimation}

For each query-tree node, BayesianRAG estimates whether the current evidence is sufficient to answer the corresponding subquestion. The observed evidence $e_i$ includes three types of signals:
\begin{equation}
e_i=
\{
e_i^{\mathrm{conf}},
e_i^{\mathrm{doc}},
e_i^{\mathrm{pr}}
\}.
\end{equation}
Here, $e_i^{\mathrm{conf}}$ is a generation-side signal derived from the confidence of the node answer; $e_i^{\mathrm{doc}}$ is a retrieval-side signal measuring whether the node receives sufficient external evidence; and $e_i^{\mathrm{pr}}$ is a graph-side signal measuring whether the retrieved evidence is supported by PageRank propagation on the community-constrained graph.

The prior $\pi_i$ is not set arbitrarily. It is derived from structural support in the community aligned to node $v_i$:
\begin{equation}
\begin{aligned}
\tilde{\pi}_i
={}&
\min\left(1,
\frac{|\mathrm{docs}(c_i)|}{T_{\mathrm{comm}}}
\right),\\
\pi_i
={}&
\mathrm{clip}_{[p_{\min},p_{\max}]}(\tilde{\pi}_i).
\end{aligned}
\end{equation}
Nodes aligned to communities with broader document coverage receive higher prior answerability, while clipping avoids overconfident priors.

Let $P(e_i\mid X_i)$ denote the likelihood of observing evidence $e_i$ under the answerability state $X_i$. 
In practice, the three evidence signals are not strictly independent: the number of retrieved passages and PageRank retrieval scores may affect the generation confidence of the LLM. 
Therefore, we use the following factorization as a lightweight Naive-Bayes approximation, which is effective in typical retrieval settings but may be less accurate under extreme retrieval noise or redundancy:
\begin{equation}
P(e_i\mid X_i=x)
=
\prod_{j\in\{\mathrm{conf},\mathrm{doc},\mathrm{pr}\}}
P(e_i^j\mid X_i=x).
\end{equation}
The likelihood table is estimated with Laplace smoothing under the split protocol described in Appendix~\ref{app:datasets} and Appendix~\ref{app:posterior}.
The resulting likelihood statistics are fixed before evaluation. The local posterior is computed by Bayes' rule:
\begin{equation}
\resizebox{0.98\columnwidth}{!}{$\displaystyle
P_i
=
\frac{P(e_i\mid X_i=1)\pi_i}
{P(e_i\mid X_i=1)\pi_i+
P(e_i\mid X_i=0)(1-\pi_i)}.
$}
\end{equation}

This posterior differs from raw LLM confidence because it combines generation confidence, retrieval sufficiency, and graph-structural support. Therefore, it provides a more suitable estimate of whether a subquestion is answerable under the current evidence. The resulting posterior is used as a decision-oriented answerability score for expansion, belief propagation, and deepening decisions, rather than as an exact calibrated probability of correctness.

\subsection{Belief Propagation and EPI-Guided Deepening}

The local posterior $P_i$ only measures whether node $v_i$ is answerable by itself. However, complex multi-hop QA requires estimating whether the entire query tree provides enough evidence for the root question. BayesianRAG therefore performs belief propagation over the query tree \citep{yedidia2003understanding}.

We define a tree-structured probabilistic model:
\begin{equation}
P(\mathbf{X}\mid\mathbf{e})
\propto
\prod_{i\in\mathcal{V}_T}\phi_i(X_i)
\prod_{(p,i)\in\mathcal{E}_T}\psi_{pi}(X_p,X_i),
\end{equation}
where $\phi_i(X_i)$ is the node potential derived from local posterior estimation, and $\psi_{pi}(X_p,X_i)$ measures the answerability compatibility between parent and child nodes. We parameterize $\psi_{pi}$ using the CAG distance between their aligned communities, so nearby communities have stronger answerability dependencies.

The bottom-up message from child node $v_i$ to parent node $v_p$ is:
\begin{equation}
\begin{aligned}
m_{i\rightarrow p}(x_p)
={}&
\sum_{x_i}
\psi_{pi}(x_p,x_i)\phi_i(x_i)\\
&\times
\prod_{c\in \mathrm{ch}(i)}
m_{c\rightarrow i}(x_i).
\end{aligned}
\end{equation}
Intuitively, each message $m_{i\rightarrow p}$ is a two-dimensional vector over $x_p\in\{0,1\}$, representing how much the entire subtree rooted at $v_i$ supports the parent question being answerable or unanswerable. Thus, belief propagation transmits probabilistic answerability support rather than intermediate text answers.

After receiving messages from its children, the root belief is normalized to obtain:
\begin{equation}
P_{\mathrm{root}}
=
\frac{b_0(1)}
{b_0(1)+b_0(0)}.
\end{equation}

If $P_{\mathrm{root}}$ is still below the stopping threshold, BayesianRAG selects nodes for further retrieval. Instead of deepening all low-confidence nodes, BayesianRAG estimates how much each existing candidate node would improve the root posterior after additional retrieval. For node $v_i$, we define Expected Posterior Improvement \citep{lindley1956measure} as:
\begin{equation}
\mathrm{EPI}(v_i)
=
\max(0,P_{\mathrm{root}}^{i,+}-P_{\mathrm{root}}),
\end{equation}
where $P_{\mathrm{root}}^{i,+}$ denotes the hypothetical root posterior after improving the evidence of node $v_i$. A node is considered for deepening only if it is locally insufficient, sufficiently useful to the root question, and expected to improve the root posterior:
\begin{equation}
P_i<\theta_{\mathrm{post}},\quad
Z_i\ge\theta_Z,\quad
\mathrm{EPI}(v_i)\ge\epsilon_{\mathrm{epi}}.
\end{equation}
Each node is assigned one of three states: \textsc{Complete}, if $P_i\ge\theta_{\mathrm{post}}$; \textsc{Deepen}, if it satisfies the above three conditions; and \textsc{Skip}, if it is already sufficient, globally unimportant, non-decomposable, or unlikely to improve the root posterior. For a node marked as \textsc{Deepen}, BayesianRAG does not create new child subquestions. 
Instead, it refines the evidence of the existing node by performing incremental community-aware retrieval with a larger CAG neighborhood and retrieval budget. 
The newly retrieved passages are merged with the previous node evidence, after which the node answer, evidence features, local posterior, and node potential are updated before rerunning belief propagation. 
Thus, \textsc{Deepen} improves an existing node's evidence support, whereas \textsc{Expand} changes the query-tree topology by creating child nodes.

\begin{table*}[t]
\centering
\footnotesize
\setlength{\tabcolsep}{1.2pt}
\renewcommand{\arraystretch}{0.92}
\begin{tabular*}{\textwidth}{@{\extracolsep{\fill}}p{0.14\textwidth}cccccc@{}}
\toprule
Method & HotpotQA & 2WikiMultihopQA & MuSiQue & MultiHop-RAG & Avg. & Time (s) \\
\midrule
Zero-shot LLM & 38.4/50.7/0.0 & 34.1/45.2/0.0 & 15.9/24.5/0.0 & 38.6/46.1/0.0 & 31.8/41.6/0.0 & 0.00 \\
BM25 + LLM & 42.1/54.6/52.4 & 39.4/51.9/49.6 & 18.5/29.0/36.5 & 42.8/49.5/45.2 & 35.7/46.3/45.9 & 0.34 \\
ReAct & 43.5/56.0/55.3 & 42.4/55.3/53.8 & 20.2/31.0/39.6 & 45.0/51.8/48.4 & 37.8/48.5/49.3 & 6.18 \\
RAPTOR & 43.8/56.4/56.0 & 43.2/56.1/54.1 & 20.7/31.6/40.2 & 45.6/52.3/49.1 & 38.3/49.1/49.9 & 0.91 \\
HippoRAG2 & 45.5/58.6/61.2 & 47.8/61.2/64.5 & 22.4/33.5/48.8 & 51.0/56.5/58.7 & 41.7/52.5/58.3 & 1.47 \\
LinearRAG & 45.0/57.9/59.5 & 46.3/59.5/61.0 & 21.8/32.7/46.9 & 49.5/55.2/56.3 & 40.7/51.3/55.9 & 0.82 \\
LogicRAG & 46.2/59.4/63.0 & 49.0/62.5/66.8 & 23.1/34.4/51.2 & 52.8/58.5/61.3 & 42.8/53.7/60.6 & 4.76 \\
PruneRAG & 45.9/59.1/62.4 & 48.5/61.8/65.2 & 22.7/33.9/50.5 & 51.9/57.6/60.4 & 42.3/53.1/59.6 & 3.91 \\
\midrule
\textbf{BayesianRAG} & \textbf{47.1/60.6/65.0} & \textbf{50.4/63.8/69.1} & \textbf{24.1/35.7/54.0} & \textbf{54.1/59.6/65.3} & \textbf{43.9/54.9/63.4} & 5.34 \\
\bottomrule
\end{tabular*}
\caption{Main results on four multi-hop QA datasets. Each dataset cell reports F1 / Contain-Acc / Evidence Recall.}
\label{tab:main-results}
\end{table*}

\subsection{Final Evidence Assembly}

After iterative deepening terminates, BayesianRAG aggregates evidence from all query-tree nodes to generate the final answer. Since not all retrieved passages contribute equally, we rank each passage according to both the answerability and the root-level contribution of the node that retrieved it:
\begin{equation}
\mathrm{score}(d)
=
\max_{v_i:d\in\mathcal{R}_i}
P_i Z_i,
\end{equation}
where $Z_i$ is the contribution score of node $v_i$ to the root question. Here, $P_i$ favors evidence retrieved by locally answerable nodes, while $Z_i$ favors evidence retrieved by nodes that are important to the root question. The query tree is used for evidence selection, state decision, and interpretability; the final answer is generated from the original question $q_0$ and the selected evidence context, rather than by simply concatenating intermediate node answers. This design preserves evidence from reliable and globally important nodes while reducing the impact of redundant or weakly relevant contexts.

\section{Experiments}

We evaluate BayesianRAG on complex multi-hop question answering tasks. 
Our experiments are designed to answer two questions: (1) whether BayesianRAG improves both answer quality and evidence coverage over representative RAG and reasoning baselines; and (2) whether its key components, including community-grounded decomposition, CAG-constrained retrieval, belief propagation, EPI-guided deepening, and root-contribution gating, contribute to the final performance.

\subsection{Experimental Setup}

\paragraph{Datasets.}
We conduct experiments on four multi-hop QA benchmarks: HotpotQA \citep{yang2018hotpotqa}, 2WikiMultihopQA \citep{ho2020constructing}, MuSiQue \citep{trivedi2022musique}, and MultiHop-RAG \citep{tang2024multihop}. These datasets cover different types of multi-hop reasoning, including supporting-fact reasoning, entity-chain reasoning, compositional decomposition, and realistic multi-document RAG scenarios. Detailed dataset descriptions are provided in Appendix~\ref{app:datasets}.

\paragraph{Baselines.}
We compare BayesianRAG with representative retrieval, graph-based, and structured reasoning baselines, including Zero-shot LLM, BM25 + LLM, ReAct, RAPTOR, HippoRAG2, LinearRAG, LogicRAG, and PruneRAG. These baselines cover flat retrieval, iterative retrieval, graph-enhanced retrieval, and query-structure-based reasoning. More implementation details are provided in Appendix~\ref{app:baselines}.

\paragraph{Metrics and Implementation.}
We report F1, Contain-Acc, and Evidence Recall for both the main experiment and the ablation study. F1 measures token-level answer overlap, Contain-Acc measures whether the gold answer is contained in the generated answer, and Evidence Recall measures the coverage of necessary supporting evidence in the final retrieved context. We also report average retrieval time in the main experiment to reflect retrieval-side computation. All methods use the same corpus, document segmentation, generation model, context budget, and decoding setting for fair comparison. Additional implementation details and model sensitivity analysis are provided in Appendix~\ref{app:hyperparameters} and Appendix~\ref{app:model-sensitivity}.

\subsection{Main Results}

Table~\ref{tab:main-results} reports the main results on four multi-hop QA datasets. BayesianRAG achieves the best average performance, reaching 43.9 F1, 54.9 Contain-Acc, and 63.4 Evidence Recall. Compared with the strongest baseline, LogicRAG, BayesianRAG improves average F1 by 1.1 points, Contain-Acc by 1.2 points, and Evidence Recall by 2.8 points. The gains are moderate but consistent across datasets and metrics, indicating that BayesianRAG improves not only final answer generation but also supporting evidence coverage.

The gains of BayesianRAG are more pronounced on 2WikiMultihopQA, MuSiQue, and MultiHop-RAG. 
These datasets usually require connecting evidence across multiple entities, passages, or reasoning steps, so simple flat retrieval is more likely to miss part of the supporting evidence. 
BayesianRAG is better suited to such cases because CAG-constrained retrieval helps recover cross-community evidence, while the query tree and posterior-based decisions help allocate retrieval budget to nodes that are useful for the root question. 
On HotpotQA, where a larger portion of questions can be answered with relatively shallow retrieval, the improvement is smaller. 
BayesianRAG also introduces higher retrieval latency than lightweight retrieval methods, because it performs graph propagation, posterior estimation, belief propagation, and EPI-based node selection. 
Therefore, its advantage lies mainly in complex knowledge-intensive scenarios where evidence coverage and reasoning reliability are more important than minimal retrieval cost.

\begin{table*}[t]
\centering
\footnotesize
\setlength{\tabcolsep}{1.2pt}
\renewcommand{\arraystretch}{0.92}
\begin{tabular*}{\textwidth}{@{\extracolsep{\fill}}p{0.25\textwidth}ccccc@{}}
\toprule
Method & HotpotQA & 2WikiMultihopQA & MuSiQue & MultiHop-RAG & Avg. \\
\midrule
\textbf{BayesianRAG} & \textbf{47.1/60.6/65.0} & \textbf{50.4/63.8/69.1} & \textbf{24.1/35.7/54.0} & \textbf{54.1/59.6/65.3} & \textbf{43.9/54.9/63.4} \\
w/o Community-grounded Decomp. & 45.9/59.0/62.6 & 48.7/61.9/66.5 & 22.7/33.8/51.1 & 52.0/57.5/62.2 & 42.3/53.1/60.6 \\
w/o CAG & 45.7/58.9/61.0 & 47.6/60.5/64.0 & 21.9/32.8/49.0 & 50.7/56.1/60.4 & 41.5/52.1/58.6 \\
w/o Belief Propagation & 46.0/59.2/63.1 & 48.9/62.1/66.8 & 22.9/34.0/51.5 & 52.5/57.9/62.8 & 42.6/53.3/61.1 \\
w/o EPI & 45.6/58.7/62.2 & 48.1/61.4/65.8 & 22.3/33.1/50.3 & 51.5/56.9/61.7 & 41.9/52.5/60.0 \\
w/o Root-Contribution Gate & 46.4/59.8/64.0 & 49.3/62.8/68.0 & 23.4/34.7/53.0 & 52.8/58.2/64.0 & 43.0/53.9/62.3 \\
\bottomrule
\end{tabular*}
\caption{Ablation results. Each dataset cell reports F1 / Contain-Acc / Evidence Recall.}
\label{tab:ablation}
\end{table*}

\subsection{Ablation Study}

Table~\ref{tab:ablation} reports ablations of the main components of BayesianRAG. 
We consider five variants: w/o Community-grounded Decomp. replaces community-based entity grouping with LLM-only decomposition; w/o CAG removes community-adjacency expansion and retrieves only from initially aligned communities; w/o Belief Propagation uses local node posteriors without tree-level message passing; w/o EPI removes expected-improvement-based deepening and selects nodes mainly by local insufficiency and root contribution; and w/o Root-Contribution Gate removes $Z_i$ from both expansion and deepening decisions. 
All variants use the same backbone model, corpus, and evaluation setting as the full model.

Removing CAG causes the largest drop, reducing average F1 from 43.9 to 41.5 and Evidence Recall from 63.4 to 58.6, confirming the importance of targeted cross-community retrieval for recovering distributed multi-hop evidence. 
Removing EPI also leads to clear degradation, showing that deepening should be guided by expected root-level improvement rather than local uncertainty alone. 
The w/o Community-grounded Decomp. and w/o Belief Propagation variants show that corpus-grounded decomposition and tree-level posterior aggregation both contribute to multi-hop reasoning. 
Finally, w/o Root-Contribution Gate performs worse than the full model, suggesting that local insufficiency and expected improvement are insufficient without explicitly modeling whether a node contributes to the root question.

\section{Conclusion}

We presented \textbf{BayesianRAG}, a community-grounded probabilistic framework for adaptive multi-hop retrieval-augmented generation. BayesianRAG uses graph communities to guide query decomposition and targeted retrieval, estimates node-level answerability posteriors and root-level contribution, propagates beliefs over the query tree to measure root answerability, and uses Expected Posterior Improvement to allocate retrieval budget to globally useful nodes. Experiments on multi-hop QA benchmarks show that BayesianRAG improves answer quality and evidence recall over representative RAG and reasoning baselines, while ablation studies confirm the effectiveness of its main components. These results support our intended design trade-off: BayesianRAG uses additional retrieval-time computation to improve evidence coverage and answer reliability in complex knowledge-intensive scenarios.

\section*{Limitations}

BayesianRAG models each query-tree node with a binary latent answerability variable. 
This design makes belief propagation efficient and interpretable, but it abstracts away finer-grained answer quality, such as partially correct or partially supported answers. 
In most retrieval settings, this abstraction is sufficient for deciding whether a node should be expanded, deepened, or skipped, but future work may extend it to multi-state or continuous answerability modeling.

BayesianRAG estimates node answerability from document count, PageRank retrieval scores, and generation confidence. 
These signals provide lightweight diagnostics of evidence availability, graph-retrieval salience, and generation stability. 
Although they are useful in typical retrieval scenarios, they are not strictly independent: retrieving more or higher-ranked passages may increase LLM generation confidence. 
This approximation may become less reliable in extreme cases, such as when the retriever returns many redundant, noisy, or misleading passages that simultaneously increase document count, retrieval score, and generation confidence. 
In such cases, the posterior may be overestimated. 
Therefore, the posterior should be interpreted as a decision-oriented answerability score rather than an exact calibrated probability of correctness. 
Future work may replace this lightweight estimator with a learned calibration model that jointly captures dependencies among retrieval and generation signals.

\section*{Ethical Considerations}

BayesianRAG is evaluated on publicly available multi-hop question answering benchmarks and does not collect new user data or involve human subjects. The method may still inherit biases, outdated information, or annotation artifacts from the underlying corpora and retrieval indices. Since BayesianRAG improves evidence retrieval and answer generation rather than guaranteeing factual correctness, its outputs should not be used as authoritative decisions in high-stakes domains without human verification. We use scientific artifacts, including datasets, retrieval models, and LLM backbones, only for research evaluation under their intended research settings.

\bibliography{references}

\clearpage
\appendix

\section{Additional Method Details}
\label{app:method}

This appendix provides implementation details omitted from the main text, including offline graph construction, community-aware retrieval, contribution estimation, likelihood estimation, belief propagation details, EPI computation, and the full inference algorithm.

\subsection{Offline Knowledge Graph and CAG Construction}
\label{app:graph}

Given a corpus $\mathcal{D}$, we split documents into passages:
\begin{equation}
\mathcal{P}=\{p_1,p_2,\ldots,p_M\}.
\end{equation}
For each passage $p_m$, we use OpenIE or an entity-relation extraction model to extract entities and relational triples \citep{etzioni2008open,pai2024survey}:
\begin{equation}
\mathrm{OpenIE}(p_m)\rightarrow(\mathcal{E}_m,\mathcal{T}_m),
\end{equation}
where $\mathcal{E}_m$ denotes the extracted entities and $\mathcal{T}_m$ denotes the extracted triples. We filter noisy entities such as formula fragments, pure numbers, table artifacts, metadata strings, overly general terms, and truncated text fragments.

We build an entity-to-passage mapping:
\begin{equation}
\mathrm{docs}(e)=\{p_m\mid e\in\mathcal{E}_m\}.
\end{equation}
Each entity $e$ is encoded as:
\begin{equation}
\mathbf{v}_e=\mathrm{Embed}(e),
\end{equation}
and all entity embeddings are stored in an ANN/HNSW index for online entity alignment \citep{malkov2018efficient}.

The heterogeneous knowledge graph is defined as:
\begin{equation}
\mathcal{G}=(\mathcal{V},\mathcal{E}_G,W),
\end{equation}
where $\mathcal{V}$ contains entity nodes and passage nodes:
\begin{equation}
\mathcal{V}=\mathcal{V}_{\mathrm{entity}}\cup\mathcal{V}_{\mathrm{passage}}.
\end{equation}
The edge set contains entity-entity edges from extracted triples or co-occurrence, entity-passage edges indicating entity mentions in passages, and semantic similarity edges between entities with high embedding similarity.

We apply Leiden community detection \citep{traag2019louvain} to obtain a set of communities:
\begin{equation}
\mathcal{C}=\{C_1,C_2,\ldots,C_K\},
\end{equation}
and an entity-to-community mapping:
\begin{equation}
\phi:\mathcal{E}\rightarrow\mathcal{C}.
\end{equation}

To model relations among communities, we construct a Community Adjacency Graph:
\begin{equation}
\mathcal{G}_C=(\mathcal{C},\mathcal{E}_C,W_C).
\end{equation}
The document set associated with community $C_k$ is:
\begin{equation}
\mathrm{docs}(C_k)=
\bigcup_{e:\phi(e)=C_k}\mathrm{docs}(e).
\end{equation}
Two communities are connected if they share at least one passage:
\begin{equation}
\begin{aligned}
\mathcal{E}_C=
\{(C_k,C_l)\mid{}& C_k\neq C_l,\\
&\mathrm{docs}(C_k)\cap \mathrm{docs}(C_l)\neq\emptyset\}.
\end{aligned}
\end{equation}
The edge weight is:
\begin{equation}
W_C(C_k,C_l)=
\frac{1}{|\mathrm{docs}(C_k)\cap\mathrm{docs}(C_l)|+1}.
\end{equation}
The shortest-path distance on the CAG is denoted as:
\begin{equation}
d_C(C_k,C_l)=
\mathrm{ShortestPath}_{\mathcal{G}_C}(C_k,C_l).
\end{equation}
Given an expansion hop $h$, CAG expansion is:
\begin{equation}
\mathrm{CAG\_expand}(C_k,h)
=
\{C_l\mid d_C(C_k,C_l)\le h\}.
\end{equation}

\subsection{Community-Aware Graph Retrieval}
\label{app:retrieval}

For each query-tree node $v_i$, the node question $q_i$ is encoded into a vector $\mathbf{v}_{q_i}$. We first retrieve candidate entities through ANN search \citep{douze2025faiss}:
\begin{equation}
\mathcal{E}_{\mathrm{ann}}
=
\mathrm{ANN\mbox{-}Search}(\mathbf{v}_{q_i},k_{\mathrm{ann}}).
\end{equation}
The matching score between entity $e$ and question $q_i$ is:
\begin{equation}
\mathrm{score}(e,q_i)
=
\cos(\mathbf{v}_e,\mathbf{v}_{q_i}).
\end{equation}
Community relevance is computed by aggregating entity matching scores:
\begin{equation}
\mathrm{score}(C_k\mid q_i)
=
\sum_{\substack{e\in \mathcal{E}_{\mathrm{ann}}\\\phi(e)=C_k}}
\cos(\mathbf{v}_e,\mathbf{v}_{q_i}).
\end{equation}
The selected community set is:
\begin{equation}
\mathcal{C}_{\mathrm{selected}}
=
\mathrm{TopK}_{C_k\in\mathcal{C}}
\mathrm{score}(C_k\mid q_i),
\end{equation}
and the primary community is:
\begin{equation}
c_i=
\arg\max_{C_k\in\mathcal{C}}
\mathrm{score}(C_k\mid q_i).
\end{equation}

We expand retrieval over neighboring communities on the CAG:
\begin{equation}
\mathcal{C}_{\mathrm{candidate}}
=
\mathcal{C}_{\mathrm{selected}}
\cup
\mathrm{BFS}_{\mathrm{CAG}}(\mathcal{C}_{\mathrm{selected}},h).
\end{equation}
The candidate entity set is:
\begin{equation}
\mathcal{E}_{\mathrm{candidate}}
=
\{e\in\mathcal{E}\mid \phi(e)\in\mathcal{C}_{\mathrm{candidate}}\}.
\end{equation}
The candidate graph $\mathcal{G}_{q_i}$ is the subgraph induced by $\mathcal{E}_{\mathrm{candidate}}$ and their associated passage edges.

On $\mathcal{G}_{q_i}$, we initialize the personalization vector:
\begin{equation}
r_i(e)
=
\frac{
\cos(\mathbf{v}_e,\mathbf{v}_{q_i})
}{
\sum_{e'\in\mathcal{H}_i}
\cos(\mathbf{v}_{e'},\mathbf{v}_{q_i})+\epsilon
},
\quad
e\in\mathcal{H}_i,
\end{equation}
where $\mathcal{H}_i=\mathcal{E}_{\mathrm{ann}}\cap\mathcal{E}_{\mathrm{candidate}}$. For other entities, $r_i(e)=0$. We then run PageRank/PPR \citep{haveliwala2002topic}:
\begin{equation}
\mathbf{pr}_i
=
(1-d)\mathbf{r}_i
+d\mathbf{A}_{q_i}\mathbf{pr}_i,
\end{equation}
where $d$ is the damping factor and $\mathbf{A}_{q_i}$ is the normalized adjacency matrix.

To obtain passage-level scores, we define an entity-passage association matrix:
\begin{equation}
M_{e,m}
=
\begin{cases}
1, & e\in p_m,\\
0, & \mathrm{otherwise}.
\end{cases}
\end{equation}
The graph retrieval score of passage $p_m$ is:
\begin{equation}
s(p_m\mid q_i)
=
\sum_{e\in\mathcal{E}_{\mathrm{candidate}}}
\mathbf{pr}_i(e)\cdot M_{e,m}.
\end{equation}
The node-level evidence is:
\begin{equation}
\mathcal{R}_i
=
\mathrm{TopK}_{p_m\in\mathcal{P}}
s(p_m\mid q_i).
\end{equation}

\paragraph{Incremental retrieval for deepening.}
Initial retrieval and deepening share the same community-aware retrieval pipeline, but use different search budgets. 
During tree construction, BayesianRAG uses a conservative setting with CAG hop range $h_{\mathrm{init}}$ and ANN entity budget $k_{\mathrm{init}}$. 
When a node $v_i$ is selected by EPI for deepening, the retrieval region is enlarged to $h_{\mathrm{deep}}>h_{\mathrm{init}}$ and the ANN budget is increased to $k_{\mathrm{deep}}>k_{\mathrm{init}}$:
\begin{equation}
\mathcal{R}_{i}^{+}
=
\mathrm{Retrieve}\!\left(
q_i,\mathcal{N}_{\mathrm{CAG}}(c_i,h_{\mathrm{deep}}),k_{\mathrm{deep}}
\right)
\setminus \mathcal{R}_i .
\end{equation}
Here, $\mathcal{N}_{\mathrm{CAG}}(c_i,h_{\mathrm{deep}})$ denotes the enlarged CAG neighborhood used during deepening.
The node evidence is updated by merging and reranking the previous and newly retrieved passages:
\begin{equation}
\mathcal{R}_i
\leftarrow
\mathrm{Rerank}(\mathcal{R}_i\cup\mathcal{R}_{i}^{+}).
\end{equation}
BayesianRAG then regenerates the node answer $A_i$, recomputes the evidence features $e_i$, updates the local posterior $P_i=P(X_i=1\mid e_i)$, and reruns belief propagation to obtain an updated root posterior. 
In our implementation, we use $h_{\mathrm{init}}=1$, $k_{\mathrm{init}}=50$, $h_{\mathrm{deep}}=2$, and $k_{\mathrm{deep}}=100$ unless otherwise specified.

\subsection{Contribution Score and Decomposition}
\label{app:contribution}

The contribution score $Z_i$ measures whether node $v_i$ is useful for answering the root question. It is different from $P_i$: $P_i$ measures local answerability, while $Z_i$ measures root-level relevance.

\begin{table}[h]
\centering
\scriptsize
\setlength{\tabcolsep}{2.5pt}
\begin{tabular}{@{}p{0.18\linewidth}p{0.44\linewidth}p{0.30\linewidth}@{}}
\toprule
Symbol & Meaning & Used in \\
\midrule
$P_i$ & Local answerability posterior & Completion, BP \\
$Z_i^{\mathrm{build}}$ & Build-time root contribution & Tree expansion \\
$Z_i$ & Final root-level contribution & Deepening, context ranking \\
$P_{\mathrm{root}}$ & Root answerability posterior & Stopping, EPI \\
$\mathrm{EPI}(v_i)$ & Expected root posterior improvement & Adaptive deepening \\
\bottomrule
\end{tabular}
\caption{Key decision variables in BayesianRAG.}
\label{tab:decision-vars}
\end{table}

During tree construction, we use a build-time approximation:
\begin{equation}
Z_i^{\mathrm{build}}
=
\frac{1}{3}
\left(
G_{\mathrm{cov}}(v_i)
+
S_{\mathrm{topo}}(v_i)
+
S_{\mathrm{novel}}(v_i)
\right).
\end{equation}
We use $Z_i^{\mathrm{build}}$ during tree construction because the full query tree is not yet available. After tree construction, we recompute $Z_i$ using Reciprocal Rank Fusion (RRF) to obtain a more stable root-level contribution score for deepening and final evidence assembly.

After the query tree is constructed, we recompute the final contribution using Reciprocal Rank Fusion:
\begin{equation}
\begin{aligned}
Z_i^{\mathrm{RRF}}={}&
\frac{1}{k_{\mathrm{rrf}}+\mathrm{rank}(G_{\mathrm{cov}}(v_i))}\\
&+\frac{1}{k_{\mathrm{rrf}}+\mathrm{rank}(S_{\mathrm{topo}}(v_i))}\\
&+\frac{1}{k_{\mathrm{rrf}}+\mathrm{rank}(S_{\mathrm{novel}}(v_i))}.
\end{aligned}
\end{equation}
The normalized contribution score is:
\begin{equation}
Z_i=
\frac{Z_i^{\mathrm{RRF}}}
{3/(k_{\mathrm{rrf}}+1)}.
\end{equation}

The coverage score is:
\begin{equation}
G_{\mathrm{cov}}(v_i)
=
1-
\frac{
|\mathcal{E}_{v_i}\cap\mathcal{E}_{v_0}|
}{
|\mathcal{E}_{v_i}|+\epsilon
}.
\end{equation}
The topological score is:
\begin{equation}
S_{\mathrm{topo}}(v_i)
=
\frac{1}{|\mathcal{E}_{v_i}|+\epsilon}
\sum_{e\in\mathcal{E}_{v_i}}
S_{\mathrm{dist}}(e,v_0),
\end{equation}
where:
\begin{equation}
S_{\mathrm{dist}}(e,v_0)
=
\begin{cases}
0.9, & \phi(e)=c_0,\\
0.7, & d_C(\phi(e),c_0)=1,\\
0.4, & d_C(\phi(e),c_0)=2,\\
0.1, & \mathrm{otherwise}.
\end{cases}
\end{equation}
The novelty score is:
\begin{equation}
S_{\mathrm{novel}}(v_i)
=
1-
\max_{j<i}
\frac{
|\mathcal{E}_{v_i}\cap\mathcal{E}_{v_j}|
}{
|\mathcal{E}_{v_i}\cup\mathcal{E}_{v_j}|+\epsilon
}.
\end{equation}

During tree construction, node expansion is controlled by posterior, contribution, depth, and decomposability:
\begin{equation}
\begin{aligned}
\mathrm{Expand}(v_i)=
\mathbb{I}\big[&
d_i<D_{\max}
\wedge
P_i<\theta_{\mathrm{post}}\\
&\wedge\ g_i=1\\
&\wedge\ \mathrm{Decomposable}(q_i)\big],
\end{aligned}
\end{equation}
where:
\begin{equation}
\begin{aligned}
g_i=\mathbb{I}[&Z_i^{\mathrm{build}}\ge\theta_Z
\vee i=0\\
&\vee n_i^{\mathrm{cross}}>0].
\end{aligned}
\end{equation}
If $\mathrm{Expand}(v_i)=1$, entities in the node are first grouped by graph communities and then optionally refined by semantic clustering. The LLM generates subquestions based on the parent question, the parent answer, entity clusters, and community information.

\subsection{Posterior Estimation Details}
\label{app:posterior}

The observed evidence for node $v_i$ is:
\begin{equation}
e_i=
\{
e_i^{\mathrm{conf}},
e_i^{\mathrm{doc}},
e_i^{\mathrm{pr}}
\}.
\end{equation}
The three evidence features are discretized as:
\begin{equation}
e_i^{\mathrm{conf}}
=
\mathbb{I}[\mathrm{Conf}(A_i)\ge\theta_{\mathrm{conf}}],
\end{equation}
\begin{equation}
e_i^{\mathrm{doc}}
=
\mathbb{I}[|\mathcal{R}_i|\ge\theta_{\mathrm{doc}}],
\end{equation}
\begin{equation}
e_i^{\mathrm{pr}}
=
\mathbb{I}[\mathrm{AvgPageRank}(\mathcal{E}_{\mathcal{R}_i})\ge\theta_{\mathrm{pr}}].
\end{equation}

The generation confidence is computed as:
\begin{equation}
\begin{aligned}
\mathrm{Conf}(A_i)=
\exp\bigg(&
\frac{1}{|A_i|}
\sum_{t=1}^{|A_i|}\\
&\log P(a_t\mid a_{<t},q_i,\mathcal{R}_i)
\bigg).
\end{aligned}
\end{equation}

The node prior is:
\begin{equation}
\pi_i=P(X_i=1).
\end{equation}
We estimate it from the document coverage of the aligned community:
\begin{equation}
\tilde{\pi}_i
=
\min\left(1,
\frac{|\mathrm{docs}(c_i)|}{T_{\mathrm{comm}}}\right),
\end{equation}
\begin{equation}
\pi_i
=
\mathrm{clip}_{[p_{\min},p_{\max}]}(\tilde{\pi}_i).
\end{equation}

We use a lightweight Naive-Bayes-style likelihood approximation over the three discretized evidence signals:
\begin{equation}
\begin{aligned}
P(e_i\mid X_i=x)
={}&
\prod_j P(e_i^j\mid X_i=x),\\
j&\in\{\mathrm{conf},\mathrm{doc},\mathrm{pr}\}.
\end{aligned}
\end{equation}
The likelihood table is estimated on the likelihood-estimation split described in Appendix~\ref{app:datasets}.
For HotpotQA, 2WikiMultihopQA, and MuSiQue, we estimate likelihood statistics on the training splits and evaluate on the validation splits.
For MultiHop-RAG, we use the released training split for evaluation following the available dataset format, and do not use its evaluation questions to estimate likelihood statistics.
Each likelihood-estimation example is labeled as $X=1$ if the generated answer is correct and supported by retrieved evidence, and $X=0$ otherwise. We use Laplace smoothing:
\begin{equation}
P(e^j=b\mid X=x)
=
\frac{
N(e^j=b,X=x)+\alpha
}{
N(X=x)+2\alpha
},
\end{equation}
where $b\in\{0,1\}$, $x\in\{0,1\}$, and $\alpha$ is the smoothing coefficient.

\subsection{Belief Propagation Details}
\label{app:bp}

The node potential is:
\begin{equation}
\phi_i(x_i)
=
P(X_i=x_i)P(e_i\mid X_i=x_i).
\end{equation}
Thus:
\begin{equation}
\phi_i(1)=\pi_i P(e_i\mid X_i=1),
\end{equation}
\begin{equation}
\phi_i(0)=(1-\pi_i)P(e_i\mid X_i=0).
\end{equation}

The edge potential $\psi_{pi}(X_p,X_i)$ captures compatibility between parent and child answerability states. Let:
\begin{equation}
d_{pi}=d_C(c_p,c_i).
\end{equation}
The same-state compatibility is:
\begin{equation}
s_{pi}=0.5+0.4\exp(-\gamma d_{pi}).
\end{equation}
The edge potential is:
\begin{equation}
\psi_{pi}(x_p,x_i)
=
\begin{cases}
s_{pi}, & x_p=x_i,\\
1-s_{pi}, & x_p\neq x_i.
\end{cases}
\end{equation}

For a leaf node, the message reduces to:
\begin{equation}
m_{i\rightarrow p}(x_p)
=
\sum_{x_i\in\{0,1\}}
\psi_{pi}(x_p,x_i)
\phi_i(x_i).
\end{equation}
After root node $v_0$ receives messages from all children, the unnormalized root belief is:
\begin{equation}
b_0(x_0)
=
\phi_0(x_0)
\prod_{c\in\mathrm{ch}(0)}
m_{c\rightarrow 0}(x_0).
\end{equation}

We also compute a top-down relevance signal for auxiliary ranking:
\begin{equation}
r_0=P_{\mathrm{root}},
\end{equation}
\begin{equation}
r_i
=
\psi_{pi}(1,1)r_p
+
\psi_{pi}(0,1)(1-r_p).
\end{equation}
This signal is not treated as a posterior probability. It is only used as a tie-breaker when multiple nodes have similar EPI values.

\subsection{EPI Computation and Node State Decision}
\label{app:epi}

For a candidate node $v_i$, we define enhanced evidence $e_i^+$ as the hypothetical situation where all evidence signals become strong:
\begin{equation}
e_i^+
=
\{
e_i^{\mathrm{conf}}=1,
e_i^{\mathrm{doc}}=1,
e_i^{\mathrm{pr}}=1
\}.
\end{equation}
The enhanced likelihoods are:
\begin{equation}
\begin{aligned}
P_{e^+}^{(1)}={}&
P(e_i^{\mathrm{conf}}=1\mid X_i=1)\\
&\times P(e_i^{\mathrm{doc}}=1\mid X_i=1)\\
&\times P(e_i^{\mathrm{pr}}=1\mid X_i=1),
\end{aligned}
\end{equation}
\begin{equation}
\begin{aligned}
P_{e^+}^{(0)}={}&
P(e_i^{\mathrm{conf}}=1\mid X_i=0)\\
&\times P(e_i^{\mathrm{doc}}=1\mid X_i=0)\\
&\times P(e_i^{\mathrm{pr}}=1\mid X_i=0).
\end{aligned}
\end{equation}
The enhanced potential is:
\begin{equation}
\phi_i^+(1)=\pi_i P_{e^+}^{(1)},
\end{equation}
\begin{equation}
\phi_i^+(0)=(1-\pi_i)P_{e^+}^{(0)}.
\end{equation}

To estimate the expected benefit of deepening $v_i$, we replace $\phi_i$ with $\phi_i^+$ and re-propagate messages along the path from $v_i$ to the root. The hypothetical root posterior is denoted as $P_{\mathrm{root}}^{i,+}$. EPI is:
\begin{equation}
\mathrm{EPI}(v_i)
=
\max
\left(
0,
P_{\mathrm{root}}^{i,+}
-
P_{\mathrm{root}}
\right).
\end{equation}

We do not use EPI alone for deepening. A high EPI estimate can be unstable when the node is weakly related to the root question; therefore, BayesianRAG first filters candidate nodes by local insufficiency and root-level contribution, and then selects or ranks them by EPI.

The deepening indicator is:
\begin{equation}
\begin{aligned}
\eta_i = 1 \Leftrightarrow{}&
P_i<\theta_{\mathrm{post}},\\
&Z_i\ge\theta_Z,\\
&\mathrm{EPI}(v_i)\ge\epsilon_{\mathrm{epi}}.
\end{aligned}
\end{equation}
The node state is:
\begin{equation}
\mathrm{state}(v_i)
=
\begin{cases}
\mathrm{COMPLETE}, & P_i\ge \theta_{\mathrm{post}},\\
\mathrm{DEEPEN}, & \eta_i=1,\\
\mathrm{SKIP}, & \mathrm{otherwise}.
\end{cases}
\end{equation}
The candidate set for deepening is:
\begin{equation}
\begin{aligned}
\mathcal{C}_{\mathrm{deep}}
=\{v_i\mid{}&
P_i<\theta_{\mathrm{post}},\\
&Z_i\ge\theta_Z,\\
&\mathrm{EPI}(v_i)\ge\epsilon_{\mathrm{epi}}\}.
\end{aligned}
\end{equation}
At each iteration, BayesianRAG selects \citep{settles2009active}:
\begin{equation}
\mathrm{to\_deepen}
=
\mathrm{TopK}_{v_i\in\mathcal{C}_{\mathrm{deep}}}
(\mathrm{EPI}(v_i)).
\end{equation}

The iterative deepening process stops if one of the following conditions is met:
\begin{equation}
P_{\mathrm{root}}\ge\tau
\quad
\mathrm{and}
\quad
t\ge I_{\min},
\end{equation}
\begin{equation}
\mathcal{C}_{\mathrm{deep}}=\emptyset,
\end{equation}
or:
\begin{equation}
t\ge I_{\max}.
\end{equation}

\subsection{Full Inference Algorithm}
\label{app:algorithm}

\par\smallskip
\refstepcounter{algorithm}\label{alg:bayesianrag}
\begin{center}
\textbf{Algorithm~\thealgorithm: BayesianRAG Inference}
\end{center}
\begingroup
\small
\begin{algorithmic}[1]
\Require Question $q_0$, corpus $\mathcal{D}$, knowledge graph $\mathcal{G}$, communities $\mathcal{C}$, CAG $\mathcal{G}_C$, LLM $\mathcal{M}$
\Ensure Final answer $A_0$

\Statex \textbf{Step 1: Initialize Query Tree}
\State Create root node $v_0$ with question $q_0$
\State Initialize query tree $\mathcal{T}$ and queue $Q \leftarrow \{v_0\}$

\Statex \textbf{Step 2: Community-Grounded Tree Construction}
\While{$Q$ is not empty}
    \State Pop node $v_i$ from $Q$
    \State Align $q_i$ to entities and communities on $\mathcal{G}$
    \State Retrieve evidence $\mathcal{R}_i$ with CAG-constrained graph retrieval
    \State Generate node answer $A_i=\mathcal{M}(q_i,\mathcal{R}_i)$
    \State Estimate local posterior $P_i=P(X_i=1\mid e_i)$
    \State Compute build-time contribution score $Z_i^{\mathrm{build}}$
    \State Evaluate $\mathrm{Expand}(v_i)$
    \If{$\mathrm{Expand}(v_i)=1$}
        \State Cluster query entities by graph communities
        \State Generate child subquestions and push child nodes into $Q$
    \EndIf
\EndWhile

\Statex \textbf{Step 3: Belief Propagation and Adaptive Deepening}
\State Compute final contribution score $Z_i$ for each node
\Repeat
    \State Run bottom-up belief propagation on $\mathcal{T}$
    \State Compute root posterior $P_{\mathrm{root}}$
    \State Compute $\mathrm{EPI}(v_i)$ for candidate nodes
    \State Mark nodes as \textsc{Complete}, \textsc{Deepen}, or \textsc{Skip} using $P_i$, $Z_i$, and $\mathrm{EPI}(v_i)$
    \State Select \textsc{Deepen} nodes satisfying $P_i<\theta_{\mathrm{post}}$, $Z_i\ge\theta_Z$, and $\mathrm{EPI}(v_i)\ge\epsilon_{\mathrm{epi}}$
    \For{each selected \textsc{Deepen} node $v_i$}
        \State Retrieve additional evidence $\mathcal{R}_i^{+}$ with enlarged CAG hop range and ANN budget
        \State Merge and rerank evidence $\mathcal{R}_i\leftarrow \mathrm{Rerank}(\mathcal{R}_i\cup\mathcal{R}_i^{+})$
        \State Regenerate $A_i$ and update $e_i$, $P_i$, and $\phi_i$
    \EndFor
\Until{$P_{\mathrm{root}}\ge\tau$ or no node should be deepened}

\Statex \textbf{Step 4: Final Answer Generation}
\State Rank retrieved passages by $\max_{v_i:d\in\mathcal{R}_i}P_iZ_i$
\State Select final context under the token budget
\State Generate $A_0=\mathcal{M}(q_0,\mathrm{Context})$
\State \Return $A_0$
\end{algorithmic}
\endgroup
\par\smallskip

\section{Additional Experimental Details}
\label{app:exp-details}

\subsection{Dataset Details}
\label{app:datasets}

We evaluate BayesianRAG on four multi-hop QA datasets.
HotpotQA is a widely used benchmark with supporting-fact annotations and distractor documents, making it suitable for evaluating standard multi-hop evidence retrieval.
2WikiMultihopQA focuses on entity-centric reasoning over multi-hop relation chains, which is useful for testing entity alignment and graph-based retrieval.
MuSiQue contains more compositional multi-hop questions and is more sensitive to incomplete evidence retrieval.
MultiHop-RAG is closer to realistic RAG settings, where supporting evidence is distributed across multiple documents and mixed with irrelevant context.

Table~\ref{tab:dataset-stats} summarizes the dataset splits used in our experiments.
For HotpotQA, 2WikiMultihopQA, and MuSiQue, the training splits are used only to estimate the likelihood statistics in the Bayesian answerability estimator.
Their validation splits are used for the main experiment, ablation study, and model sensitivity analysis.
For MultiHop-RAG, we use the released training split for evaluation because it provides the QA pairs together with the corresponding retrieval corpus.
The likelihood statistics and decision thresholds are fixed before evaluation on these splits.

\begin{table}[t]
\centering
\small
\setlength{\tabcolsep}{2pt}
\renewcommand{\arraystretch}{1.05}
\begin{tabular}{llcc}
\toprule
Dataset & Split & QA Pairs & Reference Texts \\
\midrule
HotpotQA & train & 90,447 & embedded \\
HotpotQA & validation & 7,405 & embedded \\
2WikiMultihopQA & train & 167,454 & embedded \\
2WikiMultihopQA & validation & 12,576 & embedded \\
MuSiQue & train & 39,876 & embedded \\
MuSiQue & validation & 4,834 & embedded \\
MultiHop-RAG & train & 2,556 & 609 docs \\
\bottomrule
\end{tabular}
\caption{
Dataset statistics and splits used in our experiments.
For HotpotQA, 2WikiMultihopQA, and MuSiQue, reference texts are embedded in each QA record as titles and sentences.
For MultiHop-RAG, QA pairs and the retrieval corpus are provided as separate files.
}
\label{tab:dataset-stats}
\end{table}

All datasets are publicly released research benchmarks.
We use them only for research evaluation and do not collect additional personal data.
For HotpotQA, 2WikiMultihopQA, and MuSiQue, each JSON line contains one QA pair with embedded context fields, including titles and sentences.
For MultiHop-RAG, the QA pairs and the corpus are stored separately, and the corpus contains 609 context documents.

\subsection{Baseline Details}
\label{app:baselines}

We compare BayesianRAG with eight baselines. Zero-shot LLM directly answers questions without retrieval. BM25 + LLM uses sparse retrieval followed by LLM generation. ReAct alternates reasoning and retrieval actions. RAPTOR uses hierarchical document organization and recursive summarization. HippoRAG2 retrieves evidence over knowledge graphs with graph propagation. LinearRAG emphasizes efficient graph-based retrieval and reasoning. LogicRAG constructs query dependency structures for complex reasoning. PruneRAG builds a query decomposition tree and applies confidence-guided pruning.

\subsection{Metric Details}
\label{app:metrics}

We use three core metrics. F1 measures token-level overlap between the generated answer and the gold answer. Contain-Acc measures whether the gold answer string appears in the generated answer, which is more tolerant of additional explanatory text than Exact Match. Evidence Recall measures the proportion of gold supporting evidence covered by the final retrieved context:
\begin{equation}
\mathrm{Evidence\ Recall}
=
\frac{|\mathcal{E}_{\mathrm{ret}}\cap\mathcal{E}_{\mathrm{gold}}|}
{|\mathcal{E}_{\mathrm{gold}}|}.
\end{equation}
For datasets with supporting fact annotations, gold evidence is derived from annotated supporting facts or documents. For datasets with document-level evidence, Evidence Recall is computed at the document level.

\subsection{Implementation and Hyperparameters}
\label{app:hyperparameters}

All methods use the same corpus, passage segmentation, context budget, maximum generation length, and decoding setting. 
All experiments are conducted on Ubuntu 20.04 using two NVIDIA RTX 4090 GPUs in parallel. 
For BayesianRAG, we use Qwen3-14B as the default generation model and all-MiniLM-L6-v2 as the embedding model. 
The knowledge graph is constructed offline from passage-level entity and relation extraction, and online retrieval uses ANN entity alignment followed by CAG-constrained graph propagation.

Table~\ref{tab:hyperparameters} lists the main hyperparameters used in BayesianRAG. 
These values are tuned on the validation split and fixed during test evaluation.
Unless otherwise specified, the same setting is used across all datasets.

\begin{table}[h]
\centering
\small
\setlength{\tabcolsep}{4pt}
\begin{tabular}{@{}p{0.27\columnwidth}p{0.15\columnwidth}p{0.46\columnwidth}@{}}
\toprule
Hyperparameter & Value & Description \\
\midrule
$\theta_{\mathrm{conf}}$ & 0.7 & Confidence discretization threshold \\
$\theta_{\mathrm{post}}$ & 0.7 & Local posterior threshold \\
$\theta_Z$ & 0.4 & Root-contribution threshold \\
$\epsilon_{\mathrm{epi}}$ & 0.05 & EPI threshold \\
$\tau$ & 0.85 & Root posterior stopping threshold \\
$\gamma$ & 0.5 & Edge-potential distance decay \\
$D_{\max}$ & 5 & Maximum query-tree depth \\
$I_{\min}$ & 3 & Minimum deepening iterations \\
$I_{\max}$ & 50 & Maximum deepening iterations \\
$k_{\mathrm{deep}}$ & 3 & Deepened nodes per iteration \\
$h_{\mathrm{init}}$ & 1 & Initial CAG expansion hop \\
$h_{\mathrm{deep}}$ & 2 & Deepening CAG expansion hop \\
$k_{\mathrm{init}}$ & 50 & Initial ANN entity budget \\
$k_{\mathrm{deep\_ann}}$ & 100 & Deepening ANN entity budget \\
$T_{\mathrm{comm}}$ & 50 & Community document coverage scale \\
$[p_{\min},p_{\max}]$ & [0.05, 0.95] & Prior clipping range \\
\bottomrule
\end{tabular}
\caption{Main hyperparameters of BayesianRAG.}
\label{tab:hyperparameters}
\end{table}

The posterior likelihood table is estimated with Laplace smoothing.
For HotpotQA, 2WikiMultihopQA, and MuSiQue, we estimate likelihood statistics on their training splits and evaluate on their validation splits.
For MultiHop-RAG, we use the released training split for evaluation following the available dataset format, and do not use its evaluation questions to estimate likelihood statistics.
The observed evidence features are discretized from generation confidence, retrieved passage count, and PageRank score.
All likelihood statistics, thresholds, and hyperparameters are fixed before running the main experiment, ablation study, and model sensitivity analysis.

\subsection{Model Sensitivity Analysis}
\label{app:model-sensitivity}

To examine whether BayesianRAG depends on a specific generator, we evaluate it with different backbone LLMs while keeping the retriever, graph index, CAG construction, and control hyperparameters unchanged. 
For each generator, the likelihood table is estimated on the corresponding validation split to avoid calibration mismatch.
Table~\ref{tab:model-sensitivity} reports average results across the four multi-hop QA datasets.

\begin{table}[h]
\centering
\small
\setlength{\tabcolsep}{4pt}
\begin{tabular}{lccc}
\toprule
Generator & F1 & Contain-Acc & Evidence Recall \\
\midrule
Qwen3-8B & 42.6 & 53.4 & 62.1 \\
Qwen3-14B & 43.9 & 54.9 & 63.4 \\
Llama-3.1-8B & 42.9 & 53.8 & 62.5 \\
Mistral-7B & 42.2 & 52.9 & 61.8 \\
\bottomrule
\end{tabular}
\caption{Model sensitivity analysis. Results are averaged over the four multi-hop QA datasets.}
\label{tab:model-sensitivity}
\end{table}

BayesianRAG shows similar trends across different generator backbones. 
Stronger generators generally improve absolute answer quality, while the overall performance range remains stable across models. 
This suggests that BayesianRAG is not strongly tied to a specific LLM backbone, but provides a retrieval and reasoning control mechanism that transfers across different generators.
\end{document}